\documentclass[10pt,twocolumn,letterpaper]{article}

\usepackage[pagenumbers]{cvpr}

\usepackage{amsmath,amsfonts,bm}

\def\eqref#1{equation~\ref{#1}}

\def\1{\bm{1}}

\def\vc{{\bm{c}}}

\def\vh{{\bm{h}}}

\def\vo{{\bm{o}}}

\def\vq{{\bm{q}}}

\def\vs{{\bm{s}}}

\def\vv{{\bm{v}}}

\def\vx{{\bm{x}}}

\def\vz{{\bm{z}}}

\def\mA{{\bm{A}}}

\def\mG{{\bm{G}}}
\def\mH{{\bm{H}}}

\DeclareMathAlphabet{\mathsfit}{\encodingdefault}{\sfdefault}{m}{sl}
\SetMathAlphabet{\mathsfit}{bold}{\encodingdefault}{\sfdefault}{bx}{n}

\usepackage{float}
\usepackage{flafter}
\usepackage{microtype}
\usepackage{tikz}
\usepackage{pgfplots}
\pgfplotsset{compat=1.17}
\usepackage{comment}

\definecolor{cvprblue}{rgb}{0.21,0.49,0.74}
\usepackage[pagebackref,breaklinks,colorlinks,allcolors=cvprblue,hypertexnames=false]{hyperref}

\newcommand{\method}{\textsc{PiVLA}}
\newcommand{\dataname}{{PiVLA-data}}
\newcommand{\pizero}{$\pi_0$}
\newcommand{\forcevla}{ForceVLA}

\newcommand{\NumPrototypes}{6}
\newcommand{\NumFruitCategories}{6}

\newcommand{\NumFruitEpisodes}{95}
\newcommand{\NumCartonEpisodes}{30}
\newcommand{\NumEvaluationEpisodes}{10}
\newcommand{\NumDemoEpisodes}{125}
\newcommand{\NumDemoFrames}{41{,}988}

\title{\method: Physical-Interaction-aware Vision-Language-Action Policy for Force-Sensitive Manipulation}

\author{
Hongyu Lan\textsuperscript{1,\textasteriskcentered} \quad
Chengxiao Dong\textsuperscript{1,\textasteriskcentered} \quad
Alessio Caporali\textsuperscript{1} \quad
Lei Zhang\textsuperscript{2} \quad
Xingbang Tang\textsuperscript{3}\\
Qian Chen\textsuperscript{1} \quad
Lisha Huang\textsuperscript{4} \quad
Fabio Tosi\textsuperscript{1} \quad
Stefano Mattoccia\textsuperscript{1} \quad
Jianwei Zhang\textsuperscript{2}\\
Gianluca Palli\textsuperscript{1} \quad
Claudio Melchiorri\textsuperscript{1} \quad
Matteo Poggi\textsuperscript{1} \quad
Ziren Gong\textsuperscript{1,\textdagger}\\[2pt]
\textsuperscript{1}University of Bologna \quad
\textsuperscript{2}Universit\"at Hamburg \quad
\textsuperscript{3}Southeast University \quad
\textsuperscript{4}Arts et M\'etiers ParisTech\\
{\small \textsuperscript{\textasteriskcentered}Equal contribution \quad \textsuperscript{\textdagger}Corresponding author}\\
{\tt\small \url{https://pivla-robot.github.io/}}
}

\begin{document}

\twocolumn[{%
\renewcommand\twocolumn[1][]{#1}%
\maketitle
\begin{center}
    \includegraphics[width=\textwidth]{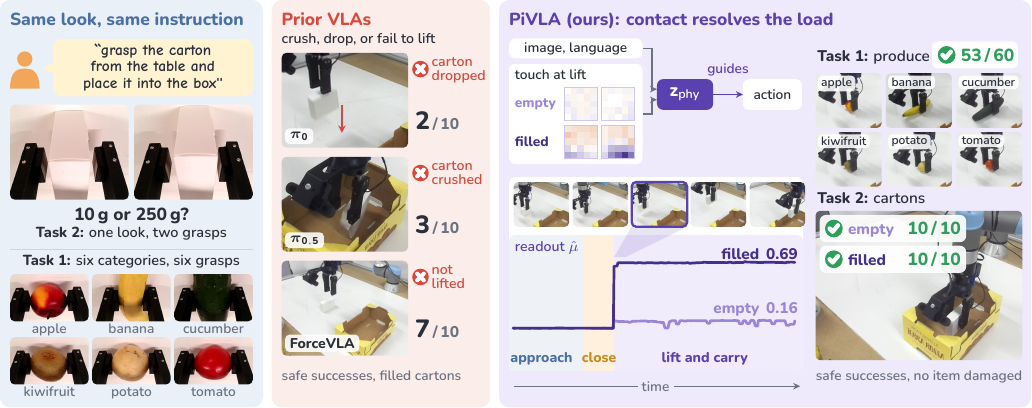}
    \captionof{figure}{\textbf{\method{} resolves through contact what vision and language cannot.}
    \emph{Left:} in Task~1, each of six named produce categories has its own grasp; in Task~2, an empty (10\,g) and a filled (250\,g) carton look identical and receive the same instruction.
    \emph{Middle:} prior VLAs fail on 3--8 of 10 filled cartons, including \forcevla{}, which receives the same contact input as \method{} (safe successes of 10; one failed trial of each is shown).
    \emph{Right:} \method{} fuses touch with image and language into the physical interaction representation $\vz_{\mathrm{phy}}$, which guides the action. In two real trials, its readout $\hat\mu$ is the same for both cartons until the lift and then separates toward the grip demonstrated for each load; the taxel maps show the change over the first second of the lift (purple: increase, orange: decrease). \method{} succeeds safely on 53 of 60 produce trials and on all 20 cartons, without damaging any object  (Table~\ref{tab:main-results}).}
    \label{fig:teaser}
\end{center}%
\vspace{0.5em}
}]

\begin{abstract}
Vision-Language-Action (VLA) models produce semantically and geometrically correct motions, yet the same motion can crush or drop an object depending on grasp force. Recent force-aware VLAs treat force as an input or control target but do not represent what interaction a given context calls for. We present \method{}, a VLA that learns an intermediate \textbf{physical interaction representation}: a dedicated token fusing vision, language, and contact, supervised by per-group distributions of safe demonstrated interaction and recurring interaction prototypes, and used to directly guide a flow-matching action expert. We validate on two real-robot tasks: i) six damage-prone produce categories, each with its own grasp, and ii) appearance-identical cartons with disjoint safe grasp intervals, where the grasp can only be resolved through contact. %
\method{} reaches the highest safe success on both tasks against force-agnostic and equal-input force-aware baselines, delivers more cartons of unseen intermediate loads than every baseline, and its readout separates the hidden loads once the object is lifted. Ablations support the combined contribution of physical supervision and direct action guidance to load-adaptive manipulation. Code will be released upon acceptance.
\end{abstract}

\section{Introduction}
\label{sec:introduction}

Vision-Language-Action models (VLAs) extend the semantic understanding of large Vision-Language Models~\citep{driess2023palme} into real-world action. By mapping visual observations and instructions into robot commands, and trained on large multi-robot demonstration corpora~\citep{oneill2024openx,khazatsky2024droid}, models such as RT-2~\citep{zitkovich2023rt2}, OpenVLA~\citep{kim2024openvla}, \pizero{}~\citep{black2024pi0}, and $\pi_{0.5}$~\citep{blackP05VisionLanguageActionModel} have made rapid progress across diverse manipulation scenarios. Pretrained vision-language knowledge gives a robot an increasingly powerful prior for deciding \emph{what to do} in the physical world.

However, correct actions do not necessarily imply safe physical interaction~\citep{brunke2022safe}. The same actions may lead to substantially different physical outcomes depending on the object, manipulation stage, and interaction dynamics. Consider two visually identical closed containers that differ only in fill level: the grasp that secures the full one visibly deforms the empty one, and the grasp the empty one tolerates lets the full one slip (Figure~\ref{fig:teaser}, left). Which case is at hand is unrecoverable from vision alone, a limit that also bounds the physical reasoning of vision-language models~\citep{gao2024physically}: it becomes available only at contact, and by the time an excessive grasp is felt, the object has already deformed. Human grasping resolves the same ambiguity by pairing a predictive grasp plan with tactile signals that correct it after contact onset~\citep{johansson2009coding}. Safe interaction thus reduces to neither recognition nor reactive force control~\citep{hogan1985impedance,raibert1981hybrid}: recognition supplies the regime a category typically requires but cannot resolve the specific instance; contact resolves the instance only after the policy has been committed. A policy must hold both, and must hold the first before contact begins.

Force-aware VLAs already address part of this, admitting force as an additional modality~\citep{yu2025forcevla} or making its regulation context-dependent through stage-dependent force prompts~\citep{liForceVLA2UnleashingHybrid2026} or tactile-feedback targets~\citep{huangTactileVLAUnlockingVisionLanguageAction2025,biVLATouchEnhancingVisionLanguageAction2025}. In each case, however, the appropriate interaction is carried by a single force value and never by a description of what the context admits. Having the contact signal is not enough: on our filled cartons, \forcevla{} fails to lift 3 of 10 although it receives the same contact input as our model (Figure~\ref{fig:teaser}, middle). The policy is never asked the prior question:
\vspace{-0.03cm}
\begin{quote}
\emph{What physical interaction should the robot maintain to accomplish the task safely?}
\end{quote}
\vspace{-0.03cm}
We argue that a VLA for safe physical interaction should learn an intermediate physical interaction representation, bridging semantic understanding and force-aware action generation. A fixed fragility label cannot express this: a single object category may admit two disjoint safe-force intervals, so no constant target is correct for all instances. We instead model appropriate physical behavior as a distribution over interaction forces, whose center describes the regime a context calls for and whose spread reflects variation among safe demonstrations. Recurring across objects and stages, these distributions, together with contact shape and stiffness, define physical interaction regimes that can be learned from contact together with vision--language context and used to guide action generation.

Our real-robot dataset separates what recognition and contact each supply. In Task~1, the instruction names one of six produce categories, each with its own grasp; in Task~2, a setting existing datasets lack, appearance and instruction are fixed while the load changes, so that the grasp each load requires is unsafe for the other. We then build \textbf{\method{}}, a physical-interaction-aware VLA in which a contextualized physical interaction token (fusing vision, language, and contact) predicts the stage-group force distribution and its interaction prototype, and directly guides action generation. Its readout is the same for both cartons until the lift begins and then separates toward the grasp demonstrated for each load (Figure~\ref{fig:teaser}, right). Our main contributions are:
\begin{itemize}
    \item \dataname{}: a real-world dataset that decouples visual appearance from physical state by construction: cartons that look the same but require grasps each unsafe for the other load.
    \item \method{}: a VLA framework that learns a physical interaction representation from fused vision--language--contact context, supervises it with distributions of safe demonstrated interaction and interaction prototypes, and uses it to guide safe, context-aware action generation.
    \item Evaluation against force-agnostic and equal-input force-aware baselines on two real-robot tasks and unseen conditions, with ablations of physical awareness, direct action guidance, and contact-derived representations.
\end{itemize}

\section{Related Work}
\label{sec:related}

We review the literature most relevant to our work.

\textbf{Vision--language--action models.}
Building on language-conditioned robot transformers~\citep{brohan2023rt1} and embodied multimodal language models~\citep{driess2023palme}, RT-2~\citep{zitkovich2023rt2} represents actions as tokens within a vision--language model; OpenVLA~\citep{kim2024openvla} provides an open fine-tunable alternative; Octo~\citep{octo2024} and RDT-1B~\citep{liu2025rdt} pair pretrained backbones with diffusion heads~\citep{chi2023diffusion} and action chunking~\citep{zhao2023act}. \pizero{}~\citep{black2024pi0} couples a pretrained VLM with a flow-matching~\citep{lipman2023flow} action expert; $\pi_{0.5}$~\citep{blackP05VisionLanguageActionModel} extends this to open-world generalization. Later work improves action tokenization~\citep{pertsch2025fast}, fine-tuning~\citep{kim2025oft}, and backbone insulation~\citep{driess2025knowledge}. Our work builds on \pizero{} and studies how an intermediate physical interaction representation complements semantic grounding in force-sensitive manipulation.

\textbf{Force-aware VLA policies.}
Classical manipulation regulates contact through impedance~\citep{hogan1985impedance} or hybrid force--position control~\citep{raibert1981hybrid}; learned policies predict such parameters from observation~\citep{hou2024acp}. ForceVLA~\citep{yu2025forcevla} integrates six-axis wrench feedback through a force-aware MoE~\citep{shazeer2017moe}; FD-VLA~\citep{zhao2026fdvla} achieves force awareness without physical sensors via force token distillation; ForceVLA2~\citep{liForceVLA2UnleashingHybrid2026} connects force awareness to hybrid force--position control via stage-dependent prompts. These methods carry force as a single input or target value. \method{} instead supervises a shared physical token with empirical tactile statistics and soft prototypes, organizing interaction regimes rather than tracking a target value.

\begin{figure*}[t]
    \centering
    \includegraphics[width=\linewidth]{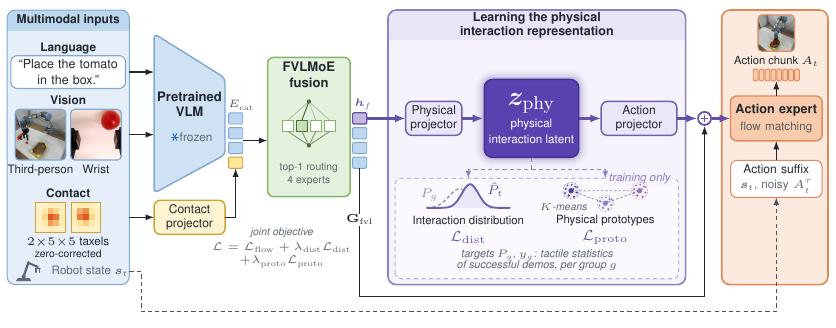}\vspace{-0.3cm}
    \caption{\textbf{Overview of \method{}.} A frozen VLM encodes the instruction and two RGB views, while a contact projector maps the 50-D contact reading (the zero-offset-corrected $5\times5$ taxel arrays of both fingertips) into a single token. The FVLMoE fusion block of ForceVLA lets this token attend to the vision--language tokens; the contextualized contact token $\vh_f$ is projected to the physical interaction latent $\vz_{\mathrm{phy}}$. A distribution head and a prototype head read $\vz_{\mathrm{phy}}$; during training, they are supervised with group targets computed from successful demonstrations ($\mathcal L_{\mathrm{dist}}$, $\mathcal L_{\mathrm{proto}}$), and their outputs are not used for control. An action projector maps $\vz_{\mathrm{phy}}$ to the physical guidance $\mG_{\mathrm{phy}}$, which is summed ($\oplus$) with ForceVLA's fusion guidance $\mG_{\mathrm{fvl}}$ and added to the hidden states of the flow-matching action expert before its output projection.}
    \label{fig:framework}
\end{figure*}

\textbf{Datasets for contact and force.}
Large-scale datasets focus on visual and linguistic generality: Open X-Embodiment~\citep{oneill2024openx}, BridgeData~V2~\citep{walke2023bridgedata}, and DROID~\citep{khazatsky2024droid} use vision and proprioception; RH20T~\citep{fang2023rh20t} adds force--torque and tactile signals. Force-aware VLA datasets record demonstrated force~\citep{yu2025forcevla,liForceVLA2UnleashingHybrid2026}; visuo-tactile corpora align touch with vision and language~\citep{fu2024tvl}. But none holds appearance fixed while physical state changes. \method{}-data does so by construction: its cartons look identical and receive the same instruction but differ in load.

\textbf{Tactile feedback for planning and control.}
Touch has been used to predict grasp outcomes~\citep{calandra2017feeling,calandra2018more}, learn multimodal representations~\citep{lee2019making,lee2020multimodal,li2022seehearfeel}, and act on contact directly~\citep{lin2024hato,huang2024vitac,xue2025reactive}, supported by vision-based tactile sensors~\citep{yuan2017gelsight,lambeta2020digit}. Tactile--language models reason about object properties from touch~\citep{yu2024octopi,yang2024unitouch}, and generalist policies have been fine-tuned with tactile inputs grounded through language~\citep{jones2025beyond}. VLA-Touch~\citep{biVLATouchEnhancingVisionLanguageAction2025} augments a base VLA via a tactile--language planner and a separate interpolant controller; Tactile-VLA~\citep{huangTactileVLAUnlockingVisionLanguageAction2025} predicts force and position targets for a hybrid controller. Our distinction is that the same token predicts stage-group tactile statistics and prototype probabilities~\citep{snell2017prototypical,caron2020swav} while directly guiding action generation, rather than post-processing chunks or supplying setpoints to a separate controller.
\section{\method{}}
\label{sec:method}

We introduce \method{}, a VLA policy that learns a physical-interaction representation instead of treating contact sensing as a reactive auxiliary input. Appropriate manipulation depends not only on what an object is but on how the robot interacts with it in each stage of the task. \method{} infers this from vision, language, and contact, supervises it with the distribution of safe demonstrated interaction, and feeds it to the action expert. Figure~\ref{fig:framework} gives an overview of our model.

\subsection{Vision--Language--Contact Inputs}
\label{sec:formulation}

At time $t$ the policy observes $\vo_t=(\mathbf I_t^{\mathrm{ext}},\mathbf I_t^{\mathrm{wrist}},\ell,\vs_t,\vc_t)$: the third-person and wrist-mounted RGB images, the language instruction $\ell$, the robot state $\vs_t\in\mathbb R^7$ (tool position, tool orientation, and gripper width), and the contact reading $\vc_t$. As in \pizero{}~\citep{black2024pi0}, a SigLIP-based VLM with a PaliGemma-style architecture encodes the two images and the instruction into $N_{VL}$ vision--language tokens of width $D_m$, $E_{VL}\in\mathbb R^{N_{VL}\times D_m}$; we keep it frozen.

Each fingertip carries a $5\times5$ taxel array with raw voltage readings $\vx_t^{L},\vx_t^{R}\in\mathbb R^{25}$. We subtract a per-episode baseline recorded with the gripper open at the start pose to obtain zero-offset-corrected readings $\tilde{\vx}_t^{L},\tilde{\vx}_t^{R}$. The contact observation is formed by concatenating the readings from both fingertips:
\begin{equation}
    \vc_t=\big[\tilde{\vx}_t^{L};\tilde{\vx}_t^{R}\big]\in\mathbb R^{50}.
    \label{eq:tactile-input}
\end{equation}
This representation preserves the spatial distribution of tactile responses throughout contact establishment, grasping, and lifting. Since the tactile voltages are not calibrated to absolute contact forces, we treat them as contact-related physical signals rather than direct force measurements. After per-dimension normalization with training-split statistics, a linear contact projector maps $\vc_t$ to a single contact token $E_c\in\mathbb R^{D_m}$.

\subsection{Vision--Language--Contact Fusion}
\label{sec:moe}
Raw contact readings are ambiguous without visual and semantic context: the same grasp can secure one object and damage another. We therefore let the contact token attend to the vision–language context through the FVLMoE fusion block that \method{} inherits from ForceVLA~\citep{yu2025forcevla}. The block passes $E_{\mathrm{cat}}=[E_{VL};E_c]\in\mathbb R^{(N_{VL}+1)\times D_m}$ through pre-norm eight-head self-attention, a feed-forward layer, and a sparse mixture of four expert MLPs with top-1 routing, each with a residual connection, and projects the result to the width $D_{\mathrm{act}}$ of the action expert. Two of its outputs are then used: (i) the trailing $T$ projected tokens, one per step of the action chunk (Section~\ref{sec:physical-action}), form ForceVLA's fusion guidance $\mG_{\mathrm{fvl}}\in\mathbb R^{T\times D_{\mathrm{act}}}$, and (ii) the hidden state at the contact position, $\vh_f\in\mathbb R^{D_m}$, is the contact token after it has attended to every vision--language token. \method{} builds its physical representation from $\vh_f$.

\subsection{Physical Interaction Representation}
\label{sec:physical-reasoning}
A physical projector $P_{\mathrm{phy}}$ (an MLP) maps the contextualized contact token to the physical interaction latent
\begin{equation}
    \vz_{\mathrm{phy}}=\frac{P_{\mathrm{phy}}(\vh_f)}{\lVert P_{\mathrm{phy}}(\vh_f)\rVert_2}\in\mathbb R^{128}.
    \label{eq:physical-token}
\end{equation}
Three branches read this one token: a distribution head and a prototype head, which are supervised during training, and an action projector that guides action generation (Section~\ref{sec:physical-action}). Because the three share $\vz_{\mathrm{phy}}$, the supervision shapes the same representation that acts on the policy.

\textbf{Supervision groups.} Appropriate contact behavior depends on the object, its physical condition, and the stage of the task. Supervision is therefore indexed by groups $g$ defined by task, condition, and stage, where the condition is the produce category in Task~1 and the carton load in Task~2 (Section~\ref{sec:data}). In Task~1, each category has a grasp group, from the start of the descent until the lift begins, and a hold group, from the lift until release. In Task~2 the load cannot be known before the lift, so both loads share one prior group until the filled carton's load cue has had time to appear; after that, frames belong to a firm group (filled) or a light group (empty). Six categories and two loads give 15 groups. Group identity selects the supervision target and is never given to the policy.

\textbf{Distribution of safe demonstrated interaction.} We summarize each frame's contact by the scalar grasp signal
\begin{equation}
    f_t=\sum_{j=1}^{25}\tilde x^{L}_{t,j}+\sum_{j=1}^{25}\tilde x^{R}_{t,j},
    \label{eq:grip-signal}
\end{equation}
the zeroed taxel sums of two fingers, in volts. For each training demonstration we average $f_t$ over the group's statistics window: the last $0.2$~s before the lift for the grasp and prior groups, which measures how tightly the closing ended; the frames after the re-grasp has stopped for the firm group; and all of the group's frames for the hold and light groups. The tactile statistics $(\mu_g,\sigma_g)$ are the mean of these episode values over the training demonstrations and their population standard deviation, floored at the $0.0051$~V noise floor, so $\sigma_g$ measures variation across safe demonstrations rather than the closing ramp inside one grasp. The target $P_g=\mathcal N(\mu_g,\sigma_g^2)$ is shared by all supervised frames of the group; it is a one-dimensional distribution of safe demonstrated interaction, distinct from the 50-dimensional input of Equation~(\ref{eq:tactile-input}). A distribution head $H_{\mathrm{dist}}$ predicts $\hat P_t=\mathcal N(\hat\mu_t,\hat\sigma_t^2)$ from $\vz_{\mathrm{phy}}$ and is trained with the forward KL divergence
\begin{equation}
    \mathcal L_{\mathrm{dist}}=\mathbb E_{t:\,m_t=1}\big[D_{\mathrm{KL}}\big(P_{g(t)}\,\big\|\,\hat P_t\big)\big],
    \label{eq:dist-loss}
\end{equation}
where $m_t$ marks frames that carry a group label, from the start of the descent until release. Head and target share one affine normalization of $f_t$, which leaves the KL unchanged, so training needs no conversion from volts to newtons.

\textbf{Physical interaction prototypes.} Groups that differ in object or task can share an interaction regime. To capture such regimes without reducing them to bins of grasp magnitude, each group is also described by contact shape and stiffness: the mean number of active taxels per finger $A_g$, the intensity-weighted center-of-pressure row $C_g$, and the condition-level slope $\kappa_c$ of $f_t$ against gripper closure during the grasp. With a robust per-dimension normalizer $R$ fit on training groups, the group descriptor is
\begin{equation}
    \vq_g=R\big([\mu_g;\log\bar\sigma_g;A_g;C_g;\kappa_c]\big)\in\mathbb R^{5},
    \label{eq:prototype-descriptor}
\end{equation}
where $\bar\sigma_g$ is the mean within-episode standard deviation of $f_t$. Offline $K$-means over the group descriptors gives $K=\NumPrototypes{}$ fixed centers, and each group receives a temperature-scaled soft assignment $y_{gk}$ over them, so that physically close regimes stay close in the target. A prototype head predicts $\hat{\mathbf p}_t=\mathrm{softmax}\big(H_{\mathrm{proto}}(\vz_{\mathrm{phy}})\big)$ under the soft cross-entropy
\begin{equation}
    \mathcal L_{\mathrm{proto}}=\mathbb E_{t:\,m_t=1}\Big[-\sum_{k=1}^{K}y_{g(t)k}\log\hat p_{tk}\Big].
    \label{eq:proto-loss}
\end{equation}
All statistics, normalizers, centers, and targets are computed after the episode split on training episodes alone and held fixed during policy optimization.

\subsection{Physical-Interaction-Conditioned Action Generation}
\label{sec:physical-action}
The action expert follows \pizero{}: it attends to the vision--language tokens and processes the robot state $\vs_t$, the flow time $\tau$, and a noisy action chunk $\mA_t^{\tau}\in\mathbb R^{T\times7}$, here $T=8$ steps at 10~Hz, each holding the tool's linear and angular velocity and a gripper command (close, hold, or open). Let $\mH^{\tau}_{\mathrm{act}}\in\mathbb R^{T\times D_{\mathrm{act}}}$ be its output hidden states. Both guidance terms are added to them before the output projection $P_{\mathrm{out}}$:

\begin{equation}
    \begin{aligned}
        &\vv_\theta^{\tau}
        = P_{\mathrm{out}}\big(
            \mH^{\tau}_{\mathrm{act}}
            + \mG_{\mathrm{fvl}}
            + \mG_{\mathrm{phy}}
        \big), \\
        &\mG_{\mathrm{phy}}
        = \alpha\,P_{\mathrm{act}}(\vz_{\mathrm{phy}}),
    \end{aligned}
    \label{eq:physical-guidance}
\end{equation}
where $P_{\mathrm{act}}$ is an MLP with one output per action step and $\alpha$ is a learned scalar gain. $\mG_{\mathrm{fvl}}$ is the fusion guidance inherited from ForceVLA, and $\mG_{\mathrm{phy}}$ is the direct physical guidance that \method{} adds. We quantify the strength of physical guidance relative to fusion guidance by $g_{\mathrm{phy}}^{\mathrm{rel}}=\lVert\mG_{\mathrm{phy}}\rVert/\lVert\mG_{\mathrm{fvl}}\rVert$, which accounts for both the learned gain and the action projector.

We keep the conditional flow-matching objective of \pizero{}: $\mathcal L_{\mathrm{flow}}$ is the mean squared error between $\vv_\theta^{\tau}$ and the target velocity $\boldsymbol\epsilon-\mA_t$ along the path $\mA_t^{\tau}=(1-\tau)\mA_t+\tau\boldsymbol\epsilon$, where $\boldsymbol\epsilon\sim\mathcal N(\mathbf 0,\mathbf I)$ and $\mA_t$ is the demonstrated action chunk, averaged over chunks with per-chunk weights. The full objective is
\begin{equation}
    \mathcal L=\mathcal L_{\mathrm{flow}}+\lambda_{\mathrm{dist}}\mathcal L_{\mathrm{dist}}+\lambda_{\mathrm{proto}}\mathcal L_{\mathrm{proto}}.
    \label{eq:total-loss}
\end{equation}
Frames without a group label contribute only to $\mathcal L_{\mathrm{flow}}$. The prototype term is introduced after a delay, so that the continuous target shapes the token before the coarser organization is imposed. The VLM stays frozen, while the action expert, the contact projector, the fusion block, and the physical branch are optimized. At inference, both guidance terms depend only on the observation, so they are computed once per action chunk and reused while integrating the flow from $\tau=1$ to $\tau=0$. Stage annotations, group targets, and prototype centers are not needed at inference: the contact input needs only the per-episode zero recorded at the start pose, $\vz_{\mathrm{phy}}$ is inferred from the current context, and the predicted distribution and prototype probabilities are auxiliary readouts, not control targets.

\section{Benchmark}
\label{sec:data}

We train and evaluate \method{} on \dataname{}, a real-robot benchmark characterized by two tasks.

\textbf{Hardware.} We use a UR5e arm with a Robotiq Hand-E gripper, bilateral $5\times5$ fingertip taxel arrays, a third-person RGB camera (ZED~2i), and a wrist-mounted RGB camera (OAK-D). The arm's six-axis force--torque sensor at the tool flange is used during data collection.

\textbf{Tasks.} Both tasks follow the same pick--transfer--place procedure; they differ in what determines the required grasp. a) \textbf{Object Package.} The robot picks a named produce item and places it in a target container. The \NumFruitCategories{} categories (apple, banana, cucumber, kiwifruit, potato, tomato) differ in mass, shape, and compliance, and the instruction names the category, so vision and language identify which grasp is required. b) \textbf{Tactile Payload Sensing.} The objects are lidded, opaque paper cartons of one size, either empty (about 10~g) or filled (about 250~g). Appearance and instruction are the same for both, but the grasp needed to lift the filled carton visibly deforms the empty carton, while the light grasp cannot lift the filled one. The required grasp can therefore be inferred only from contact, and only once the lift begins.

\textbf{Data Collection.} Demonstrations are collected with shared control. Object position and yaw vary across episodes, so the operator aligns the gripper horizontally while a script controls descent, closing, lift, transport, and placement. Closing stops at a category-specific tactile threshold, using the same light threshold for both carton loads. Cartons are first lifted at $2$~mm/s for $5$~mm; a flange pull of at least $0.45$~N triggers scripted grasp reinforcement to the firm threshold while the lift continues. The load-dependent part of the grasp is therefore produced by the script rather than selected by the operator. The flange wrench is recorded for collection but is not a policy input; the policy must recover the load cue from the fingertip arrays.

\textbf{Bench Thresholds.} For each produce category, bench trials find the lowest grasp signal $f_t$ that lifts its heaviest instance with a centred grasp. The initial closing threshold is $1.2$ times this value and is raised during collection for potato, cucumber, and banana. For cartons, the light threshold is $0.15$~V and the firm threshold is $0.70$~V. The firm threshold carries the filled carton in 20/20 bench trials but visibly deforms an empty carton.

\textbf{Dataset.} We record \NumDemoEpisodes{} accepted demonstrations comprising \NumDemoFrames{} frames at 10~Hz: two RGB views, robot state, bilateral taxel voltages, the flange wrench, and commanded actions. Task~1 contributes \NumFruitEpisodes{} demonstrations (15 per category and 20 for banana), and Task~2 contributes \NumCartonEpisodes{} (15 per load). The collection uses four physical instances per produce category and ten cartons shared across both loads. Episodes with premature contact, contact alignment error above $4$~mm, failed lifts, drops, or placement outside the target are voided and re-recorded.

\textbf{Annotation and Splits.} Supervised frames are assigned to condition--stage groups from recorded gripper commands, contact events, and arm motion (Section~\ref{sec:physical-reasoning}). One episode per condition is held out for validation (8 episodes), leaving 117 for training. All tactile statistics, targets, the \NumPrototypes{} prototypes, and normalizers are fit on training episodes only.

\newcommand{\PivlaFilled}{10}
\newcommand{\PivlaFilledPct}{100}
\newcommand{\PivlaTaskTwo}{100}  %
\newcommand{\PivlaAll}{91.3}     %

\begin{table*}[t]
    \caption{\textbf{Safe success (\%) on both tasks.} Each cell: 10 trials on held-out instances. Avg.: mean over the conditions of a task; Overall: mean over all eight conditions (80 trials). Dmg.: trials in which the object was damaged, out of 80. Contact: whether the policy receives the contact input. Bold: best in each column.}\vspace{-0.3cm}
    \label{tab:main-results}
    \label{tab:task1-summary}%
    \centering
    \small
    \renewcommand{\arraystretch}{0.9}
    \resizebox{\linewidth}{!}{
    \setlength{\tabcolsep}{8pt}
    \begin{tabular}{lccccccccccccc}
        \toprule
        & & \multicolumn{7}{c}{Task~1: Object Package} & \multicolumn{3}{c}{Task~2: Cartons} & & \\
        \cmidrule(lr){3-9}\cmidrule(lr){10-12}
        Model & Contact & Apple & Ban. & Cuc. & Kiwi & Pot. & Tom. & Avg. & Empty & Filled & Avg. & Overall & Dmg.$\downarrow$ \\
        \midrule
        \pizero{} & -- & 70 & 50 & 60 & 70 & 60 & 80 & 65.0 & \textbf{100} & 20 & 60.0 & 63.8 & 2 \\
        $\pi_{0.5}$ & -- & 60 & 60 & 70 & 80 & 80 & 70 & 70.0 & 90 & 30 & 60.0 & 67.5 & 3 \\
        \midrule
        \forcevla{} & \checkmark & 80 & 80 & 80 & \textbf{90} & 80 & \textbf{90} & 83.3 & 90 & 70 & 80.0 & 82.5 & 3 \\
        \textbf{\method{}} & \checkmark & \textbf{90} & \textbf{90} & \textbf{90} & 80 & \textbf{100} & 80 & \textbf{88.3} & \textbf{100} & \textbf{100} & \textbf{100} & \textbf{91.3} & \textbf{0} \\
        \bottomrule
    \end{tabular}}
\end{table*}

\section{Experiments}
\label{sec:results}

We evaluate \method{} on the two tasks introduced in Section~\ref{sec:data} to answer the four following questions.
\textbf{Q1:} When is contact feedback necessary for safe manipulation?
\textbf{Q2:} Does a physical interaction representation improve on equal-input force fusion?
\textbf{Q3:} How do physical supervision and direct action guidance contribute to load adaptation?
\textbf{Q4:} Does $\vz_{\mathrm{phy}}$ respond to contact-revealed load, and does the policy adapt to unseen loads?
Section~\ref{sec:results-main} answers Q1--Q2, Section~\ref{sec:results-ablation} Q3, and Section~\ref{sec:results-analysis} Q4.

\subsection{Experimental Setup}
\label{metrics}

\textbf{Baselines.} All policies start from \pizero{}~\citep{black2024pi0} ($\pi_{0.5}$ from its own base model~\citep{blackP05VisionLanguageActionModel}), are fine-tuned on the same demonstrations with the same recipe, and keep the vision--language weights frozen. \emph{No-force \pizero{}} and \emph{$\pi_{0.5}$} receive the images, the instruction, and the robot state, including the gripper width. \emph{\forcevla{}}~\citep{yu2025forcevla} fuses a six-axis force--torque signal into \pizero{} through its FVLMoE block; we replace that signal with the 50-D contact input of \method{}, so the two policies share the backbone, the contact input, and the fusion block, and differ only in the physical branch.

\textbf{Evaluation.} Each policy runs \NumEvaluationEpisodes{} trials per condition on object instances absent from the demonstrations. All policies use the same set of object placements, with the policy order alternated between rounds. The policy produces every motion, including closing, lift, and release; the collection-time closing stop and re-grasp trigger are disabled. The primary metric is \emph{safe success}: the object reaches the target with no permanent damage. Damage is scored as a permanent crease or dent remaining after release; deformation that is visible during the grasp but recovers after release is not counted as damage. Failures are classified as \emph{not lifted} (the fingers contact the object but do not lift it), \emph{dropped}, \emph{damaged}, or \emph{other}.

\subsection{Main Results}
\label{sec:results-main}

Table~\ref{tab:main-results} shows that \method{} achieves the highest safe success on both tasks, reaching 91.3\% overall versus 82.5\% for the equal-input \forcevla{} baseline, 67.5\% for $\pi_{0.5}$, and 63.8\% for \pizero{}. The 8.8-percentage-point gain over \forcevla{} is accompanied by zero object damage across all 80 main-evaluation trials, making \method{} the only evaluated policy with no damaged objects.

\textbf{Category-conditioned interaction (Task~1).}
The named categories and visible geometry provide a category-level grasp prior. Across these conditions, \method{} achieves 88.3\% safe success versus 83.3\% for \forcevla{}, with no produce damage. This result shows that the physical representation supports the distinct interaction requirements of multiple categories within one policy. Task~2 then holds appearance and instruction fixed to examine adaptation when the required grasp depends on hidden physical state.

\textbf{Contact resolves the hidden load (Task~2, Q1).} \method{} safely completes all 20 empty- and filled-carton trials. The no-contact policies achieve 90--100\% safe success on empty cartons and 20--30\% on filled cartons. Their performance separates across loads despite unchanged appearance and instruction. This concentrates the benefit of contact in the condition where an externally identical object requires a stronger grasp, linking contact feedback to adaptation to hidden physical state.

\textbf{Representation gains are largest under hidden load (Q2).} \forcevla{} and \method{} share the backbone, 50-D contact input, and fusion block. The physical branch improves safe success by 5 percentage points on category-specified produce and 20 points on appearance-identical cartons. This cross-task pattern is consistent with the representation's role in resolving interaction requirements that vision and language leave ambiguous. The equal-input comparison connects the gain to how contact is represented and used to guide action.

\begin{figure*}[t]
    \centering
    \includegraphics[width=\linewidth]{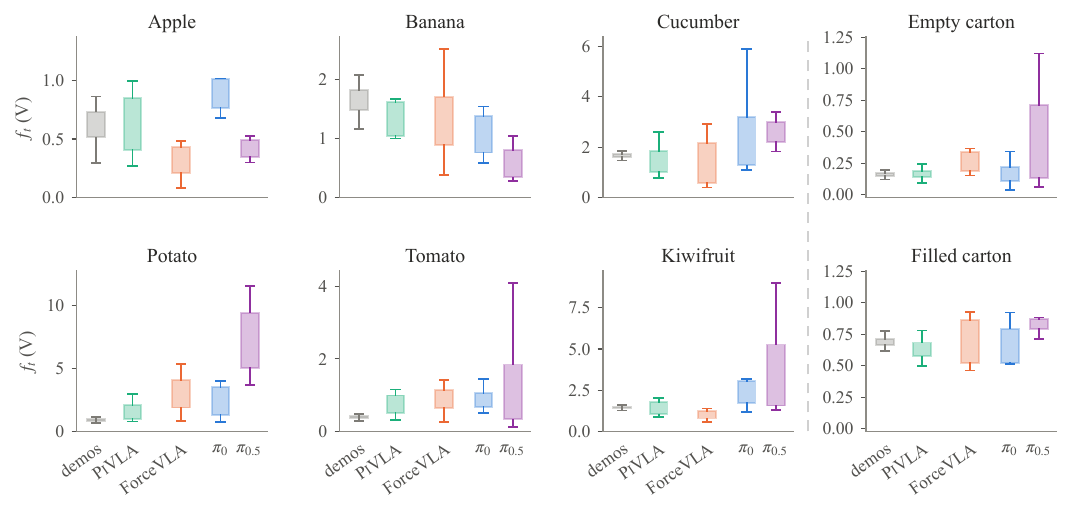}\vspace{-0.5cm}
    \caption{\textbf{Grasp profiles during successful execution.} Distributions of the grasp signal $f_t$ from lift onset until the gripper opens, conditioned on successful trials.}

    \label{fig:grasp-hold}
\end{figure*}

\textbf{Successful execution with load-dependent interaction.} Figure~\ref{fig:grasp-hold} shows that successful delivery accommodates substantially different grasp profiles across policies. The demonstrations occupy a narrow band because closing stops at a preset threshold (Section~\ref{sec:data}). On appearance-identical cartons, \method{} follows the distinct demonstrated grasp levels for empty and filled loads, approximately $0.16$\,V and $0.69$\,V, while safely completing both conditions. This associates successful handling with selecting an interaction level appropriate to the contact-revealed load. The cross-policy variation on produce further shows why task outcomes and grasp profiles provide complementary evidence about physical interaction.

\begin{table*}[t]
    \caption{\textbf{Ablations on filled cartons.} \checkmark: component kept. All rows form $\vz_{\mathrm{phy}}$ from the contextualized contact token $\vh_f$ and use one trained checkpoint per variant. The variants are evaluated on held-out cartons in one shared session. Filled and Empty: trial outcomes for the respective loads. $\vz_{\mathrm{phy}}$ cos.: mean cosine similarity between all sample pairs in a training batch, averaged over the last 10\% of training ($\approx1$: collapsed). Tactile rise: trials whose tactile sum rises during the first 15~mm of lift.}\vspace{-0.3cm}
    \label{tab:ablation-results}
    \centering
    \small
    \renewcommand{\arraystretch}{0.9}
    \resizebox{\linewidth}{!}{
    \setlength{\tabcolsep}{12pt}
    \begin{tabular}{ccclcccc}
        \toprule
        $\mathcal L_{\mathrm{dist}}$ & $\mathcal L_{\mathrm{proto}}$ & $\mG_{\mathrm{phy}}$ & Variant & Filled $\uparrow$ & Empty $\uparrow$ & $\vz_{\mathrm{phy}}$ cos. & Tactile rise \\
        \midrule
        -- & -- & \checkmark & Architecture only & 5/10 & 4/5 & 0.99 & 6/10 \\
        -- & \checkmark & \checkmark & Prototype only & 5/10 & 5/5 & 0.10 & 5/10 \\
        \checkmark & -- & \checkmark & Distribution only & 5/10 & 5/5 & 0.19 & 7/10 \\
        \checkmark & \checkmark & -- & No extra guidance & 7/10 & 5/5 & 0.11 & 7/10 \\
        \midrule
        \checkmark & \checkmark & \checkmark & \textbf{\method{}} (full) & \textbf{10/10} & --- & 0.11 & \textbf{9/10} \\
        \bottomrule
    \end{tabular}}
\end{table*}

\subsection{Ablation Studies}
\label{sec:results-ablation}

Table~\ref{tab:ablation-results} examines the complementary roles of physical supervision and direct action guidance. The four ablated variants complete 19/20 empty-carton trials in aggregate, while filled-carton success is 5/10 to 7/10 per variant. The comparison therefore focuses on the interaction change required when the hidden load becomes apparent during lift.

\textbf{Supervision structures interaction; guidance couples it to action (Q3).} The supervised variants maintain diverse embeddings (mean pairwise cosine $0.10$--$0.19$), compared with $0.99$ for architecture-only training. Combining both supervision terms with direct guidance raises filled-carton lifting from 5/10 for either single-loss variant to 10/10 for the full model. This links the joint physical targets to learning interaction structure useful for manipulation. The direct-path comparison then tests how that structure participates in action: the full model and \emph{no extra guidance} both reach a mean cosine of $0.11$, while adding physical guidance raises lifting success from 7/10 to 10/10. The pathway has relative magnitude $g_{\mathrm{phy}}^{\mathrm{rel}}=0.36$. Together, these comparisons support complementary roles for organizing physical interaction in the representation and coupling it to the action expert.

\textbf{Grasp reinforcement follows the emergence of load evidence.} The behavioral difference appears at lift onset, when the payload begins loading the grasp. \method{} increases its tactile sum during the first 15~mm of lift in 9/10 trials, compared with 7/10 for \emph{distribution only} and 5/10 for \emph{prototype only}. The timing connects the full model's lifting performance with adjustment as the hidden load becomes observable. Together with its empty-carton results in the main evaluation, this supports load-dependent grasp regulation during the transition from contact to carrying.

\begin{table}[t]
    \centering
    \small
    \caption{\textbf{Load generalization and geometry transfer.} Ten trials per condition. Cartons: safe success (\%) at the 10-g and 250-g training loads and unseen 120-g and 180-g loads, with appearance and geometry fixed. Zucchini: an unseen object addressed with the cucumber instruction; Task: delivered, Safe: delivered without permanent damage.}
    \label{tab:generalization}\vspace{-0.3cm}
    \label{tab:geometry-diagnostic}
    \setlength{\tabcolsep}{5pt}
    \resizebox{\linewidth}{!}{%
    \begin{tabular}{lccccccc}
        \toprule
        & & \multicolumn{4}{c}{Carton mass (g)} & \multicolumn{2}{c}{Zucchini} \\
        \cmidrule(lr){3-6}\cmidrule(lr){7-8}
        & & {\scriptsize seen} & \multicolumn{2}{c}{\scriptsize unseen} & {\scriptsize seen} & \multicolumn{2}{c}{\scriptsize unseen} \\[-2pt]
        Model & Contact & 10 & 120 & 180 & 250 & Task & Safe \\
        \midrule
        \pizero{} & -- & \textbf{100} & 90 & 60 & 20 & 0 & 0 \\
        $\pi_{0.5}$ & -- & 90 & 80 & 60 & 30 & 80 & 0 \\
        \forcevla{} & \checkmark & 90 & 70 & 90 & 70 & 10 & \textbf{10} \\
        \textbf{\method{}} & \checkmark & \textbf{100} & \textbf{100} & \textbf{100} & \textbf{100} & 0 & 0 \\
        \bottomrule
    \end{tabular}}
\end{table}

\begin{figure}[t]
    \centering
    \begin{tikzpicture}
    \begin{axis}[
        width=\linewidth, height=5.5cm,
        xlabel={Carton mass (g)}, ylabel={$\lambda$ while carried},
        xmin=-10, xmax=270, ymin=-0.2, ymax=1.1,
        xtick={10,60,120,180,250}, ytick={0,0.5,1},
        legend style={font=\scriptsize, at={(0.02,0.98)}, anchor=north west, draw=none, fill=none, cells={anchor=west}, row sep=-2pt},
        tick label style={font=\scriptsize}, label style={font=\small},
    ]
    \addplot[only marks, mark=*, mark size=1.3pt, color=violet] coordinates {
        (10,-0.02) (10,0.00) (10,0.01) (10,-0.01)
        (60,-0.01) (60,0.00) (60,-0.01)
        (120,-0.01) (120,0.44) (120,0.37) (120,0.11)
        (180,0.67) (180,0.53)
        (250,0.59) (250,0.98) (250,0.43) (250,0.89)};
    \addlegendentry{sweep}
    \addplot[only marks, mark=o, mark size=1.3pt, color=orange] coordinates {
        (132,0.20) (132,0.24) (132,0.29) (132,0.33) (132,0.38) (132,0.42) (132,0.47) (132,0.51) (132,0.56) (132,0.60)
        (192,0.30) (192,0.34) (192,0.39) (192,0.43) (192,0.48) (192,0.52) (192,0.57) (192,0.61) (192,0.66) (192,0.70)};
    \addlegendentry{eval.}
    \addplot[color=violet, thick] coordinates {(10,-0.01) (60,-0.01) (120,0.23) (180,0.60) (250,0.72)};
    \addlegendentry{sweep mean}
    \end{axis}
    \end{tikzpicture}\vspace{-0.3cm}
    \caption{\textbf{The readout separates the loads once the carton is lifted.} $\lambda=(\hat\mu-\mu_{\mathrm{empty}})/(\mu_{\mathrm{filled}}-\mu_{\mathrm{empty}})$ is the predicted grasp mean during carrying, relative to the empty and filled training targets. Purple points: 17/20 successful sweep trials, including 9/12 at 60--180~g; line: per-load means. Three sweep attempts at 60 and 180~g slip during lift. Orange circles depict unseen-load ranges at 120~g and 180~g; their individual positions are illustrative, not per-trial measurements.}
    \label{fig:representation}
\end{figure}
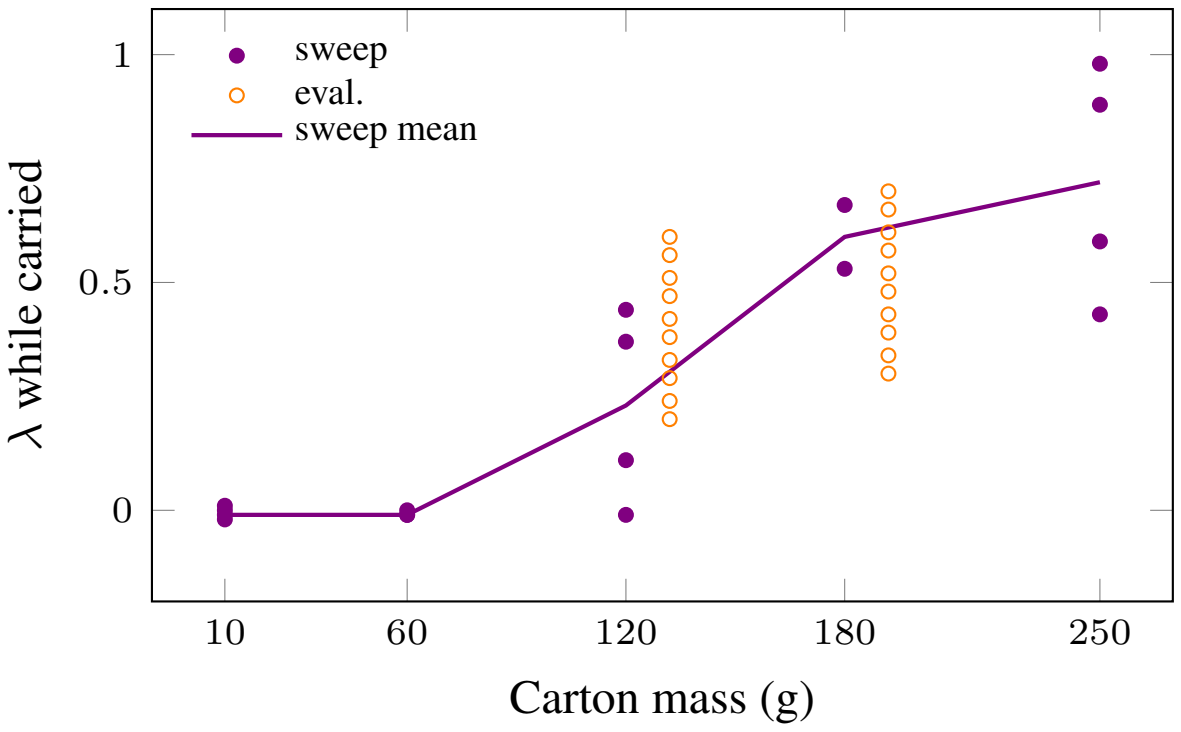

\subsection{Contact-Conditioned Representation and Load Transfer}
\label{sec:results-analysis}

\textbf{From a shared prediction to load-conditioned interaction (Q4).} The distribution head probes how $\vz_{\mathrm{phy}}$ responds as contact makes the hidden load observable. We express its predicted mean $\hat\mu$ as $\lambda$, its position between the empty and filled training targets, averaged during carrying (Figure~\ref{fig:representation}).
To probe the readout at finer load steps, we additionally run a five-mass sweep with the same protocol: four trials each at 10, 60, 120, 180, and 250 g.
Before lift, the readout is identical across loads; during carrying, it becomes load-dependent (Spearman $\rho=0.83$ over the 17 successful sweep trials). Across all \method{} carton trials with a carrying phase, mean $\lambda$ is $-0.01$ for empty cartons and $0.85$ for filled cartons, with unseen 120-g and 180-g loads at intermediate values of $0.35$ and $0.45$ ($\rho=0.66$). The transition from a shared prediction to load-dependent estimates aligns the readout with the availability of physical evidence. Intermediate values at unseen loads extend this organization beyond the two training conditions.

\textbf{Generalization to unseen loads (Q4).}
The 120-g and 180-g tests vary payload within the training carton appearance and geometry, between the 10-g and 250-g training endpoints. \method{} safely completes 20/20 trials, compared with 16/20 for \forcevla{}, 15/20 for \pizero{}, and 14/20 for $\pi_{0.5}$ (Table~\ref{tab:generalization}). Successful execution at these intermediate payloads, together with intermediate physical readouts, supports transfer of learned interaction regimes to load conditions absent from training.

\textbf{Geometry transfer probes grasp formation.} The zucchini columns in Table~\ref{tab:generalization} examine a new geometry under the cucumber instruction. First contact occurs at about 40~mm, narrower than for any training cucumber. Across their 30 trials, \method{}, \pizero{}, and \forcevla{} lift one zucchini; $\pi_{0.5}$ delivers 8/10 objects with visible indentations, yielding 0/10 safe successes. The divergence between delivery and safe success shows that transport completion can mask permanent deformation on a new shape. Geometry transfer therefore evaluates shape-appropriate grasp formation and object preservation alongside the fixed-geometry load adaptation above. Two zucchini are shared across all policies and are not replaced.

The readout and behavior provide complementary evidence: physical predictions change when the load becomes observable, and the policy handles unseen loads under fixed appearance and geometry.

\section{Conclusion}
\label{sec:conclusion}

We presented \method{}, a VLA policy that learns a physical interaction representation linking vision, language, and contact to action. Distributional and prototype supervision organize the same physical token that directly guides the flow-matching action expert. On the real robot, \method{} achieves 88.3\% safe success across six produce categories and 100\% across both carton loads, reaching 91.3\% overall with zero object damage in 80 trials. It also safely completes all 20 trials at unseen intermediate loads. Under identical contact inputs, its carton safe success is 20/20 versus 16/20 for the force-aware baseline in both the main and unseen-load evaluations. Its readout responds to the hidden load after lift onset, while ablations support the combined contribution of physical supervision and direct action guidance. These results establish physical interaction as a learned representation linking multimodal context to action in force-sensitive manipulation.

\textbf{Limitations and future work.} The current supervision summarizes safe demonstrated interaction at the task--condition--stage level, and evaluation uses a single robot and gripper. Building on the observed adaptation to unseen loads, future work will investigate finer-grained supervision that captures instance-specific properties and evolving contact dynamics. We will also explore geometry-aware grasp adaptation for novel objects and evaluate transfer across robot embodiments, extending the physical interaction representation to more diverse manipulation settings.

\section*{LLM Usage Statement}
We used Claude (Anthropic), a large language model, as an assistant in writing and in software development. In the manuscript, it edited text drafted by the authors, translated author drafts into English, and formatted the LaTeX source, tables, and references. In the project code, it helped write and review the training, data-processing, and robot-control software and the scripts that tabulate the evaluation logs. The task design, robot experiments, and conclusions are the authors' own; every reported number was checked against the raw logs, and the authors take full responsibility for the content.

{
    \small
    \bibliographystyle{ieeenat_fullname}
    \bibliography{references}
}

\end{document}